\documentclass{article}
\usepackage[T1]{fontenc}
\usepackage{algorithmic}
\usepackage[hidelinks]{hyperref}
\let\papercontentsline\addcontentsline
\usepackage[preprint]{icml2027}
\let\addcontentsline\papercontentsline
\hypersetup{bookmarksnumbered=true,bookmarksdepth=2}
\usepackage{amsmath,amssymb,booktabs,graphicx,url,xcolor}
\DeclareMathSizes{9}{9}{7}{5}
\definecolor{inkblue}{HTML}{365484}
\AtBeginDocument{\hypersetup{linkcolor=inkblue,citecolor=inkblue,urlcolor=inkblue}}
\hypersetup{pdfauthor={Zhaoyang Liu, Shutong Ding, Panxin Tao, Yimiao Zhou, Jingya Wang, Ye Shi},pdfsubject={Dexterous Hand-Object Tracking Control with simulated contact supervision and no tactile policy inputs},pdfkeywords={Dexterous Hand-Object Tracking Control, privileged information, tactile sensing, world models}}
\icmltitlerunning{TacMimic: Dexterous Hand-Object Tracking Control}
\newcommand{\lead}[1]{\par\noindent\textbf{#1}\enspace}
\newcommand{\widefig}[3]{\begin{figure*}[t]\centering\includegraphics[width=\textwidth]{figures/#1}\caption{#2}\label{#3}\end{figure*}}
\newcommand{\tabled}[2]{%
  \begin{table}[!htb]
    \caption{#1}\centering #2%
  \end{table}}
\newcommand{\inlinefigure}[3]{%
  \begin{figure}[!htb]
    \centering\includegraphics[width=\linewidth]{figures/#1}%
    \caption{#3}\label{#2}%
  \end{figure}}
\begin{document}
\twocolumn[{
\icmltitle{TacMimic: Tactile-Aware World Model Is All You Need\texorpdfstring{\\}{ }for Dexterous Hand-Object Tracking Control}
\begin{center}
\textbf{Zhaoyang Liu}\textsuperscript{1,2,$*$}\quad
\textbf{Shutong Ding}\textsuperscript{1,2,$*\dagger$}\quad
\textbf{Panxin Tao}\textsuperscript{1,2}\quad
\textbf{Yimiao Zhou}\textsuperscript{1,2}\quad
\textbf{Jingya Wang}\textsuperscript{1,2}\quad
\textbf{Ye Shi}\textsuperscript{1,2,$\dagger$}\\[3pt]
{\small\textsuperscript{1}ShanghaiTech University\qquad
\textsuperscript{2}InstAdapt\qquad
\textsuperscript{$*$}Equal contribution\qquad \textsuperscript{$\dagger$}Co-corresponding authors}
\end{center}
\noindent\includegraphics[width=\textwidth]{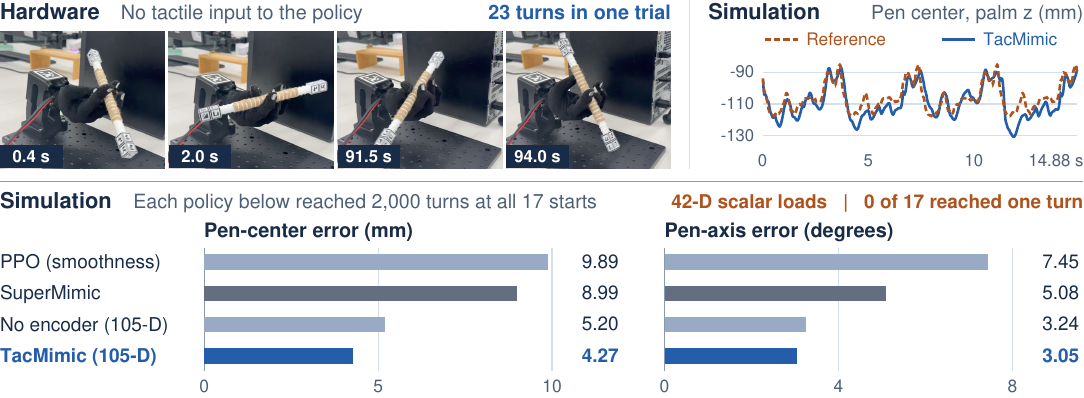}\par
\vspace{5pt}
\begin{minipage}{\textwidth}\small\refstepcounter{figure}\label{fig:handover}\textit{Figure \thefigure.}
\textbf{Dexterous Hand-Object Tracking Control without tactile policy inputs.} Top left, one physical trial. Top right, the pen center along the palm $z$-axis in simulation. Bars show mean errors for the four policies that reached the cap at every start. Table~\ref{tab:outcomes} includes the 42-feature policy and relaxed PPO, which stopped early.
\end{minipage}
\vskip .17in
}]
\makeatletter\global\icml@noticeprintedtrue\makeatother
\begingroup
\setlength{\leftmargini}{1.8em}
\pdfbookmark[1]{Abstract}{paperabstract}
\begin{abstract}
\frenchspacing
\spaceskip=.25em plus .14em minus .1em\relax
\setlength{\baselineskip}{12.61pt}
\setlength{\parfillskip}{0pt}
\hyphenpenalty=300\relax

Recent advances in model-based reinforcement learning (MBRL) have enabled robots to track complex motions with high precision. However, extending this success to dexterous hand-object tracking remains challenging due to its inherently contact-rich dynamics. Even subtle changes in finger actions can trigger abrupt contact transitions, making it difficult for world models to accurately capture the sensitivity of object motion to control inputs and potentially leading to unreliable gradients for policy optimization.
To address this challenge, we propose TacMimic, an MBRL algorithm that learns dexterous hand-object tracking policies through a tactile-aware differentiable world model. We find that tactile signals, particularly local contact force vectors, help the world model more accurately capture the sensitivity of object motion to control inputs. Motivated by this finding, we design a structured tactile encoder that integrates regional contact features across fingers and the palm. The world model jointly predicts motion and contact forces, recursively propagating predicted contact states through imagined rollouts for policy optimization. Crucially, TacMimic leverages tactile information exclusively during training, eliminating the need for tactile sensing at deployment.
We evaluate TacMimic on a challenging continuous pen-spinning task in both simulation and the real world. Experimental results demonstrate that TacMimic outperforms a leading MBRL baseline, reducing the mean object center position error by 52.5\% and the mean axis angular error by 39.9\% across 17 initial placements in simulation. Further analysis reveals that TacMimic achieves more accurate one-step motion predictions and action Jacobian estimates. In a zero-shot deployment on a Wuji Hand~2, TacMimic successfully completes 23 consecutive rotations without any tactile feedback.
\end{abstract}
\endgroup

\widefig{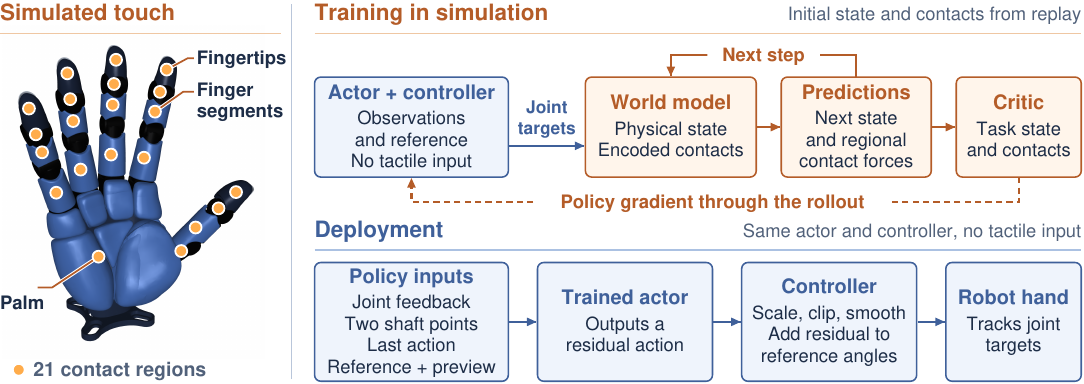}{\textbf{Learning from simulated touch.} Orange dots mark 21 contact regions on the Wuji Hand~2 \citep{wujimodel}. The world model uses predicted motion and contact in the next transition. The dashed arrow shows the policy gradient. At deployment, the actor and residual controller run without the world model, critic or tactile input.}{fig:method}

\section{Introduction}

Recent advances in model-based reinforcement learning (MBRL) have demonstrated remarkable progress in robotic motion tracking, enabling humanoid robots to reproduce complex whole-body motions with high precision \citep{super}. By learning differentiable world models, MBRL enables efficient policy optimization through backpropagation across imagined trajectories \citep{decoupled}. An important extension of motion tracking is dexterous hand-object tracking control, where a robotic hand must coordinate its finger movements while manipulating an object along a prescribed trajectory \citep{dextrack,dma}. This capability is fundamental to acquiring complex dexterous manipulation skills from human demonstrations. However, extending the success of MBRL to such tasks remains challenging due to their inherently contact-rich dynamics.

Unlike conventional motion tracking, dexterous hand-object tracking involves frequent and intricate contact interactions between multiple fingers and the manipulated object. Even subtle changes in finger actions can trigger abrupt transitions between sticking, sliding, and separation, significantly altering the subsequent object motion. Such dynamics pose a fundamental challenge for differentiable world models. In particular, policy optimization through backpropagation relies on the model's ability to accurately characterize the sensitivity of future states to control inputs. A world model may achieve low motion prediction errors while providing inaccurate action derivatives, potentially leading to unreliable policy gradients \citep{suhgrad,zhongcontact,nablamimic}. Accurately modeling contact dynamics and their influence on action sensitivity is therefore crucial for learning precise dexterous tracking policies.

The sensitivity of hand-object dynamics to control inputs is highly dependent on the evolving contact state. For example, during continuous pen spinning, a slight change in the release timing of one finger may have little effect if the other fingers already support the pen, but may otherwise disrupt its rotation. In our analysis, we find that multiple fingers simultaneously share the load in 94.6\% of the sampled frames (Figure~\ref{fig:loads}). While visual and proprioceptive observations primarily describe the kinematic state of the hand and object, tactile signals provide complementary information about contact locations, force magnitudes, and force directions. Such information can help differentiable world models capture how contact conditions shape the response of the hand-object system to control inputs. Existing approaches have demonstrated the benefits of incorporating tactile feedback directly into dexterous manipulation policies \citep{rotateit,anyrotate}. However, their reliance on tactile observations at inference time limits deployment on robotic hands without tactile sensors \citep{leap}. This motivates a central question: \emph{Can tactile supervision of a differentiable world model improve dexterous hand-object tracking in model-based reinforcement learning without requiring tactile sensing at deployment?}

To address this question, we propose \textbf{TacMimic}, an MBRL algorithm that learns dexterous hand-object tracking policies through a tactile-aware differentiable world model (Figure~\ref{fig:method}). Our key insight is that tactile information can serve as privileged supervision for learning the underlying contact dynamics. Specifically, we design a structured tactile encoder that extracts finger-specific contact features through shared weights and integrates them with a separate palm representation. The resulting tactile representation is incorporated into the world model, which jointly predicts motion and regional contact forces across 21 hand regions. By recursively propagating predicted contact states through imagined rollouts, TacMimic enables policy gradients to capture how changes in contact interactions influence future motion. Tactile information is also provided to the critic for value estimation. Crucially, the policy itself receives no tactile input during either training or deployment, enabling direct transfer to physical robotic hands without tactile sensing.

Our main contributions are summarized as follows:
\begin{enumerate}
    \setlength{\itemsep}{3pt}
    \setlength{\parsep}{0pt}
    \setlength{\parskip}{0pt}
    \item \textbf{Tactile-aware model-based reinforcement learning.} We propose TacMimic, an MBRL algorithm that incorporates structured tactile representations and contact dynamics prediction into a differentiable world model, enabling precise dexterous hand-object tracking without tactile policy inputs.
    \item \textbf{Understanding the role of tactile information.} We systematically investigate how different tactile representations affect motion prediction, action sensitivity, and tracking performance. Our experiments reveal the importance of local contact force vectors in capturing contact-rich dynamics and improving action Jacobian estimation.
    \item \textbf{High-precision tracking and real-world deployment.} TacMimic outperforms a leading MBRL baseline, reducing mean object center position error and axis angular error by 52.5\% and 39.9\%, respectively. Furthermore, TacMimic achieves zero-shot transfer to a physical Wuji Hand 2, completing 23 consecutive pen rotations without tactile feedback in a single trial.
\end{enumerate}

\section{Related Work}

\subsection{Dexterous Hand-Object Tracking Control}

Learned controllers can reach target poses \citep{dapg,dactyl}, reorient diverse objects \citep{generalreorient,dextreme}, and sustain rotation \citep{hora,horacode,swiftspin}. Recent work improves dynamic manipulation through policy refinement \citep{pens,penspincode,robopser} and adaptation to real joint dynamics \citep{dexndm}. Tracking also constrains timing. A hand can maintain the target rotation rate on average yet fall out of phase with the reference during a finger exchange.

Human grasp and motion datasets \citep{contactpose,arctic,dexhoi} support retargeting across embodiments \citep{quasisim,morphmpc,imagidex}. DexTrack combines imitation and reinforcement learning to follow human references \citep{dextrack}, while DexMimicAnything trains one controller across objects and motions \citep{dma}. Residual policies correct commands using local contact errors \citep{oath} or execution feedback \citep{redext}. AdaDexTrack adjusts the reference online to limit drift \citep{adadextrack}.

\begin{table*}[t]
\caption{\textbf{Use of contact in training and deployment.} Feedback denotes passing predicted regional forces to the next transition (--- if unreported). The last two columns describe the deployed policy.}
\label{tab:prior}
\centering\small\setlength{\tabcolsep}{2pt}\renewcommand{\arraystretch}{1.15}
\begin{tabular*}{\textwidth}{@{\extracolsep{\fill}}llccl@{}}
\toprule
Method & Training use & Feedback & Touch & Other policy inputs\\
\midrule
RotateIt \citep{rotateit} & Multimodal actor & --- & Yes & Vision, joints\\
Sharpa Wave \citep{sharpa} & Actor history & --- & Yes & Joint feedback\\
Scaffolder \citep{scaffold} & Privileged model & --- & No & Joints, start and goal poses\\
PenSpin \citep{pens} & Teacher & --- & No & Proprioceptive history\\
ContactForge \citep{forge} & Distance prediction & --- & No & Hand and object state, reference\\
\textbf{TacMimic} & \textbf{Model and critic} & \textbf{Yes} & \textbf{No} & \textbf{Joints, pen, reference, prior action}\\
\bottomrule
\end{tabular*}
\end{table*}

\subsection{Tactile Sensing and Learning with Privileged Information in Dexterous Manipulation}

Touch supports manipulation without vision \citep{yin,anyrotate,baoding} and complements vision during reorientation \citep{rotateit,vitacdex}. Its utility depends on sensor placement \citep{taxelplacement} and representation. The center of pressure reveals load shifts that binary flags miss \citep{beyondbinary}. Using touch as policy input requires sensors at deployment.

A critic \citep{asymac} or predictive model \citep{scaffold,scaffoldcode} can use information withheld from the policy. PTLD estimates state from touch at deployment \citep{ptld}, whereas ZeroTouch infers contact from images \citep{zerotouch}. DexTaG distills a policy from glove data for use without touch \citep{dextag}.

\subsection{Model-Based Reinforcement Learning and Contact Dynamics Modeling}

First-order model-based RL differentiates returns through short rollouts \citep{shac,decoupled}. SuperMimic learns a differentiable model for whole-body tracking \citep{super}. Related work extends this approach to arms \citep{armwm}, hands \citep{leapwm,dexsuper,sharpa}, and whole-body interaction \citep{dexic}. Small changes in action can alter impact timing and policy gradients \citep{suhgrad,zhongcontact,hybridtransitions}. Accurate motion predictions need not imply accurate action derivatives.

Contact dynamics can be simulated \citep{difftactile} or learned from real interactions \citep{contactdyn}. Video models predict the effects of finger motion \citep{dexwm} and the evolution of touch \citep{dextacwam}. Local geometry helps world models anticipate contact \citep{dexify,contactwm}. ContactForge predicts hand--object distances across skills \citep{forge}. DynaMimic predicts support-link wrenches \citep{dynamimic}, while Toccata predicts the net wrench on the object \citep{toccata}.

However, the net wrench alone does not reveal how fingers share the load. To capture this distribution, \textbf{TacMimic} jointly predicts motion and regional contact forces, yielding action Jacobians that agree more closely with the simulator's than those of a model trained without touch. By backpropagating through the predicted shifts in load, TacMimic learns to track object position and axis direction more accurately with the same reference and policy inputs. Because only the world model and critic use simulated touch, we can deploy the policy zero-shot on hardware without tactile sensors or a contact estimator.

\begingroup
\setlength{\parskip}{3pt plus 0.6pt minus 1pt}
\clubpenalty=5000
\widowpenalty=5000
\displaywidowpenalty=5000
\captionsetup{skip=5pt}
\setlength{\abovedisplayskip}{7pt plus 2pt minus 2pt}
\setlength{\belowdisplayskip}{7pt plus 2pt minus 2pt}
\begingroup
\setlength{\parskip}{5pt}
\section{TacMimic}
\label{sec:method}

TacMimic is based on the model-based RL algorithm of SuperMimic \citep{super}. We augment its world model and critic with regional contact forces.

\subsection{Dexterous Hand-Object Tracking Control \mbox{without tactile observations}}

State $s_t$ includes joint angles, object pose and their velocities. Write $p_t,v_t$ for the pen center and directed unit axis in the palm frame. The actor observes $o_t$, comprising 20 joint angles, velocities scaled by 0.25, two ordered shaft points and the last raw action $a_{t-1}$. We bound each coordinate $x$ of $p_t\pm d v_t$ by $b\tanh(x/b)$ with $d=0.10$\,m and $b=0.15$\,m. Roll about the shaft is unobserved.

Each reference frame stacks 20 desired angles $q_t^\star$, six bounded point coordinates and 21 three-dimensional link positions. The reference $g_t$ includes the current frame and ten preview frames at offsets $5,10,\ldots,50$. The actor $\pi_\theta$ with parameters $\theta$ outputs $a_t$. The controller adds a residual $\delta_t$ to form joint targets $u_t$,
\begin{equation}
 \begin{aligned}
 a_t&=\pi_\theta(o_t,g_t),\quad u_t=q_t^\star+\delta_t,\\
 \delta_t&=(1-\eta)\delta_{t-1}+\eta\,\mathrm{clip}(\kappa a_t,-m,m).
 \end{aligned}
 \label{eq:actor}
\end{equation}
We scale by $\kappa=0.5$, clip at $m=0.6$ rad and smooth with $\eta=0.5$. Neither actor nor controller observes contact.
\par\endgroup

\subsection{Modeling the distribution of contact forces}

We divide the hand into the palm and four regions per finger (three segments and the tip). Each region supplies a flag and summed normal load (42 entries). A contact requires a solver constraint and nonpositive separation at the last physics substep. Inactive rows are zero.

\textbf{Force direction.} We append the three components of the resultant force on each region from the pen in the local link frame. The resulting $c_t\in\mathbb R^{21\times5}$ has 105 entries. With forces in newtons we apply $\log(1+x)$ to loads and $\operatorname{asinh}(x)$ to signed components.

TacMimic's encoder $E_\phi$ shares weights across fingers and fuses their features with a separate palm representation. The unencoded variant passes the same 105 entries directly.

We jointly fit the transition and encoder with parameters $\phi$. Hats denote predictions. Omitting fixed context and a collision output,
\begin{equation}
 (\hat s_{t+1},\hat c_{t+1}) =
 F_\phi\bigl(\hat s_t,u_t,E_\phi(\hat c_t)\bigr).
 \label{eq:model}
\end{equation}
Only $(\hat s_0,\hat c_0)=(s_0,c_0)$ comes from measurement. Predicted contact probabilities gate the positive load and signed force features before feedback. True labels supervise every valid step.

\lead{Model supervision.}
For $K$-step windows from replay $\mathcal D$,
\begin{equation}
 \mathcal L_F=\mathbb E_{\mathcal D}\!
 \sum_{t=0}^{K-1}m_t
 \bigl(\alpha\ell_{s,t}+\ell_{c,t}+\beta\ell_{\mathrm{aux},t}\bigr).
 \label{eq:model-fit}
\end{equation}
The mask $m_t$ is one through termination and zero thereafter. For $\ell_s$, we express orientation error as a rotation vector and divide each state error by the running standard deviation of its increments (with a floor) before squaring and averaging. The contact loss $\ell_c$ combines mean flag cross-entropy with smooth L1 losses (threshold 1) on ungated load and force predictions. We average force components, then average each regression term over active regions, assigning zero if none are active. The auxiliary loss sums finger collision cross-entropies. We use $\alpha=1$, $\beta=0.1$.

\subsection{Policy gradients through predicted contact}

During policy optimization Eq.~\ref{eq:actor} supplies the targets in Eq.~\ref{eq:model}. The critic $V_\psi$ with parameters $\psi$ evaluates task and contact features $z_t$. The reward $r_t$ favors accurate tracking of both trajectories. Let $q_t\in[0,1]$ denote soft continuation, $S_0=1$, $S_{t+1}=S_t q_t$, $\gamma$ the discount and $H$ the rollout horizon. We optimize $\theta$ for the expected return from sampled replay states
\begin{equation}
 \mathcal J(\theta)=\mathbb E\!\left[
 \sum_{t=0}^{H-1}\gamma^t S_t r_t
 +\gamma^H S_H V_\psi(z_H)\right].
 \label{eq:return}
\end{equation}
\lead{Differentiable continuation.}
Let $e_t$ be the predicted center error in meters and $d_t$ the dot product of predicted and reference axes. With logistic function $\sigma$ and predicted failure probability $f_t$, we use
\[
 q_t=\sigma\!\left(\frac{0.05-e_t}{0.002}\right)
     \sigma\!\left(\frac{d_t-0.5}{0.02}\right)(1-f_t).
\]
We set $f_t=0$ for the first 300 actor updates and then cap it at 0.1. A failure head learns from simulator terminations excluding timeouts. The actor update differentiates through $q_t$. Closed-loop evaluation uses hard thresholds (Section~\ref{sec:eval}).

\lead{How contact enters the gradient.}
Fix $\hat s_t$, $\hat c_t$ and $u_{t+1}$. Including the encoder in the transition, the chain rule gives
\begin{equation}
 \frac{\partial \hat s_{t+2}}{\partial u_t}
 =
 \underbrace{\frac{\partial \hat s_{t+2}}{\partial \hat s_{t+1}}
 \frac{\partial \hat s_{t+1}}{\partial u_t}}_{\text{through motion}}
 +
 \underbrace{\frac{\partial \hat s_{t+2}}{\partial \hat c_{t+1}}
 \frac{\partial \hat c_{t+1}}{\partial u_t}}_{\text{through contact}} .
 \label{eq:contactpath}
\end{equation}
Each second-step partial holds the other input fixed. The second term lets a release affect later motion through a redistribution of load. The policy update also differentiates through later actions.

The current contact can shape a one-step response. The second term, through \emph{predicted} contact, first enters at two steps. One-step tests cannot isolate it.

If different fingers carry the load in two otherwise similar grasps, the model may assign different effects to the same command. Both gradients update one policy whose inputs exclude contact.

\lead{Value learning.}
Write $V_t=V_\psi(z_t)$. We compute a $\lambda$-return backward from $G_H=V_H$ and fit the critic to detached targets over $0\le t<H$ via
\begin{align}
 G_t &= r_t+\gamma q_t\big[(1-\lambda)V_{t+1}
                    +\lambda G_{t+1}\big], \label{eq:lambda}\\
 \mathcal L_V &= \mathbb E_t\big[(V_t-\operatorname{sg}(G_t))^2\big].
 \label{eq:value}
\end{align}
Here $\lambda\in[0,1]$ interpolates between one-step and recursive targets, $\operatorname{sg}$ stops gradients and $\mathbb E_t$ averages all imagined transitions uniformly.

\subsection{Learning from simulator replay}

\begin{figure}[tbp]
\begin{minipage}{\columnwidth}
\fontsize{10pt}{12.75pt}\selectfont
\hrule height .8pt\vspace{4pt}
\refstepcounter{algorithm}\label{alg:training}
\noindent\textbf{Algorithm \thealgorithm}\enspace TacMimic training in simulation
\vspace{4pt}\hrule\vspace{3pt}
\begin{algorithmic}[1]
\raggedright
\setlength{\itemsep}{1.8pt}
\STATE Collect simulated transitions in replay buffer $\mathcal D$.
\FOR{each training iteration}
    \STATE Act with $\pi_\theta(o_t,g_t)$ in parallel environments.
    \STATE Store states, contacts and executed targets in $\mathcal D$.
    \FOR{each model update}
        \STATE Sample windows of $K$ transitions from $\mathcal D$.
        \STATE Replay targets through $F_\phi$ from the initial state and contact in each window.
        \STATE Fit $F_\phi$ with Eq.~\ref{eq:model-fit} and train the failure predictor.
    \ENDFOR
    \IF{model warmup is complete}
        \STATE Sample fresh starting states and contacts from $\mathcal D$.
        \STATE Set $(\hat s_0,\hat c_0)=(s_0,c_0)$ for each sampled start.
        \STATE Unroll $H$ steps using predicted motion and contacts.
        \STATE Freeze $F_\phi$, critic and failure head parameters. Update $\theta$ through their inputs using Eq.~\ref{eq:return}.
        \STATE Regress the critic on this rollout's detached returns (Eqs.~\ref{eq:lambda}--\ref{eq:value}).
    \ENDIF
\ENDFOR
\STATE Export the actor for use with the controller in Eq.~\ref{eq:actor}.
\end{algorithmic}
\vspace{2pt}\hrule height .8pt
\end{minipage}
\end{figure}

\lead{From replay to policy gradients.}
We first fit the model to recorded sequences of joint targets. Replaying the executed commands keeps the supervisory signal aligned with the observed transitions, including those near a loss of contact. During policy optimization, the actor generates new targets at each predicted state. Both procedures start from measured contact and subsequently use model predictions.

We fit eight-step windows (0.16\,s) and optimize returns over 32 steps (0.64\,s). The longer horizon lets a command affect the return through a subsequent release or grasp. It also exposes the actor to accumulated model error. We therefore evaluate both horizons on the same sequences (Table~\ref{tab:horizon}).

\lead{Tracking objective.}
We reward agreement with the reference pen center, two shaft points, hand links and joint angles. The two points jointly constrain displacement and axis direction. Additional costs penalize abrupt commands, actuator loading and finger collisions. The reward contains no term for matching regional contact forces. This allows the hand to redistribute load while tracking the same object trajectory.

Appendix~\ref{app:training} specifies the optimization schedule and reward. Appendix~\ref{app:transfer} describes the physical and visual perturbations used to train the actor for transfer.

\section{Experiments}
\subsection{Dexterous Hand-Object Tracking Control}
\label{sec:eval}

We evaluate how accurately a gloved right Wuji Hand~2 tracks coordinated finger and pen motion in MuJoCo \citep{wujimodel,mujoco}. The 744-frame reference spans two turns (14.88\,s) and repeats throughout each trial. We fix the initial hand configuration, velocities and phase. Relative to the nominal start, 16 additional pen placements displace the center by 2.91--15.22\,mm and rotate the pen by $3.17^\circ$--$26.89^\circ$ in 3D. Training also varies placement. Appendix~\ref{app:scene} details the scene, resets and scoring.

\inlinefigure{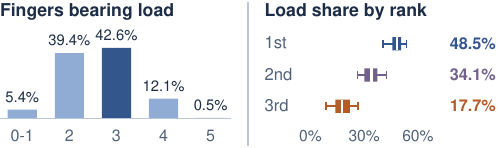}{fig:loads}{
\textbf{How fingers share the load.} Left, number of loaded fingers in a TacMimic replay. Right, ranked shares of total finger load (palm excluded) for the 5,386 three-finger samples. Boxes span quartiles, whiskers the 5th to 95th percentiles and labels give marginal medians.}

\lead{Why model load?}
In one cycle per start, at least two fingers carried positive normal load in 94.6\% of 12,648 samples. When three carried load, the largest share had median 48.5\% (Figure~\ref{fig:loads}). Flags alone leave this distribution unspecified.

\lead{Matched comparison.}
The SuperMimic baseline uses the same actor inputs, reward and auxiliary finger collision loss as TacMimic. Its model and critic omit regional pen contacts. We add 42 or 105 features to the model and critic, then compare the two 105-dimensional models with and without a shared finger encoder. We evaluate deterministic actions.

We include two auxiliary PPO comparisons \citep{ppo}. One penalizes action changes more strongly and the other relaxes hand tracking. Both runs ended in segmentation faults before 20,000 iterations. We use the last saved checkpoints (14,000 and 8,000, respectively). Rewards and budgets differ.

\lead{Scoring.}
After executing $u_t$, we compare the resulting pen center and axis with the reference used for that command,
\begin{equation}
 e_t^p=\|p_{t+1}-p_t^\star\|_2,\quad
 e_t^v=\arccos(v_{t+1}^{\top}v_t^\star).
 \label{eq:metrics}
\end{equation}
Stars denote references. We clip the dot product to $[-1,1]$ and report degrees. A center error above 50\,mm or axis error above $60^\circ$ ends a trial before that step earns credit.

\subsection{Which contact representation helps?}
\label{sec:ablation}

\lead{Precision at fixed endurance.}
We compare tracking errors over 2,000 net turns. We project the axis onto the best-fit reference plane, unwrap its azimuth relative to the start and divide by $2\pi$. Reversals subtract progress. We count first crossings in the reference direction and stop at the cap. Errors average over time, then equally over starts.

\tabled{\label{tab:outcomes}\textbf{Closed-loop tracking on one repeating reference.} Lower errors are better. Counts give starts reaching each turn threshold out of 17. We report errors only for policies that reach the cap from every start. Dimension refers to regional~training~features.}{
\small\setlength{\tabcolsep}{1.4pt}\renewcommand{\arraystretch}{1.21}
\begin{tabular*}{\columnwidth}{@{\extracolsep{\fill}}lrrccc@{}}
\toprule
&\multicolumn{2}{c}{Mean error $\downarrow$} & \multicolumn{3}{c}{Turns reached}\\
\cmidrule(lr){2-3}\cmidrule(l){4-6}
Policy & Center (mm) & Axis ($^\circ$) & \makebox[1.55em]{1} & \makebox[1.55em]{16} & 2,000\\\midrule
SuperMimic &8.99&5.08&17&17&17\\
Scalar (42-D)&---&---&0&0&0\\
No encoder (105-D)&5.20&3.24&17&17&17\\
\textbf{TacMimic (105-D)}&\textbf{4.27}&\textbf{3.05}&17&17&17\\\midrule
PPO (smoothness)&9.89&7.45&17&17&17\\
PPO (relaxed)&---&---&17&0&0\\
\bottomrule
\end{tabular*}}

\lead{Scalar versus vector forces.}
A binary flag and a normal load per region give $21\times2=42$ features. This policy never completed a turn. It exceeded the center tolerance at 12 starts and the axis tolerance at five. Its best progress was 0.115 turns. Adding three local force components per region gives $21\times5=105$ features. With these features, even the unencoded variant reached 2,000 turns at every start.

A normal load measures compression. The local force vector also describes tangential loading, which can change as a finger redirects the shaft even at similar compression. Even without an encoder, the vector model learns to predict these components.

\lead{Representation versus encoding.}
Mean center error fell from 8.99 to 5.20\,mm with unencoded vectors and then to 4.27\,mm with a shared finger encoder. Axis error fell from $5.08^\circ$ to $3.24^\circ$ and then $3.05^\circ$. The second change reduced errors by 17.8\% and 5.8\% relative to the unencoded model. Both variants receive the same contact measurements.

\lead{Paired precision.}
Four policies reached the cap in all trials. TacMimic had the lowest errors at every start. Its reductions relative to SuperMimic ranged from 4.71 to 4.72\,mm and $2.02^\circ$ to $2.04^\circ$ across starts. The mean reductions were 52.5\% and 39.9\%, computed before rounding. Relative to smoothness PPO, the reductions were 56.8\% and 59.0\%. Relaxed PPO exceeded the axis tolerance before its second turn on every trial. Performance beyond the cap is unknown.

\widefig{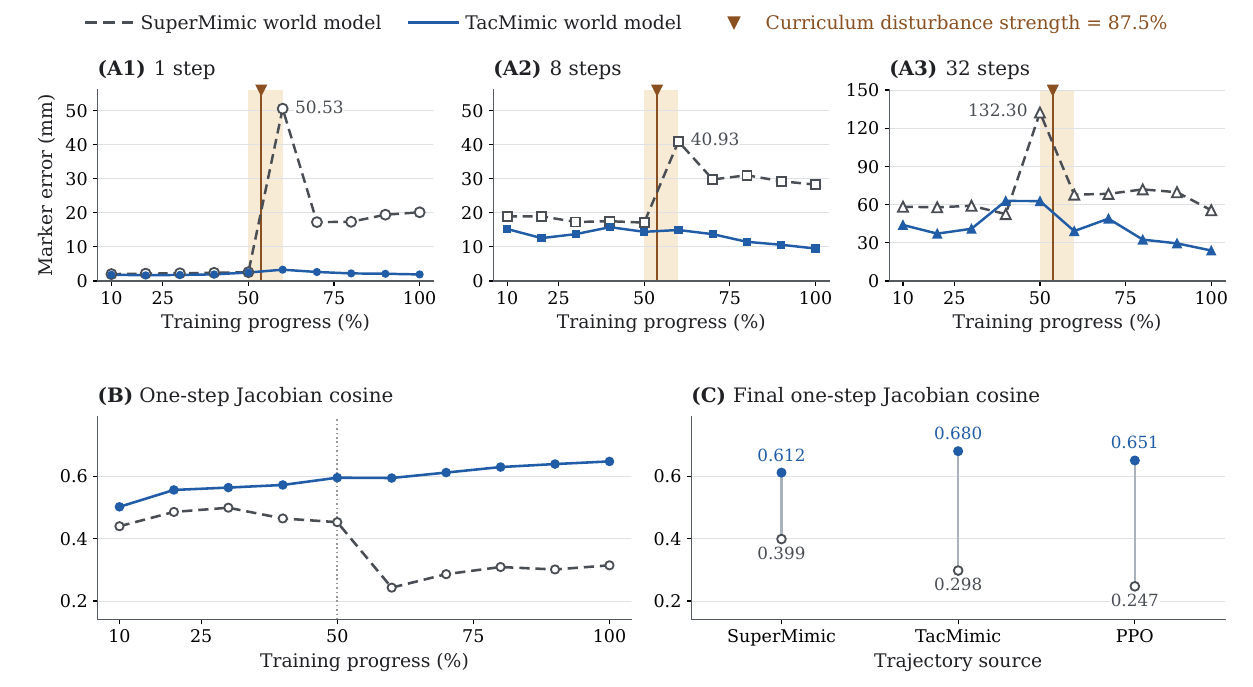}{\textbf{Matched replay.} (A1--A3) Mean marker error at steps 1, 8 and 32, respectively. A3 uses a wider vertical scale. Shading spans 80--100\% curriculum disturbance strength. Above 87.5\% (inverted triangles), the joint-target hold limit rises from four to five steps. (B) One-step Jacobian cosine over training (dotted line at 50\%). (C) Final one-step cosine by trajectory source (408 probes each). PPO supplies trajectories only.}{fig:diagnostics}

\subsection{Motion prediction and action sensitivity}
\label{sec:diagnostic}

\lead{Matched replay.}
We collect 51 new trajectories using three final policies (SuperMimic, TacMimic, smoothness PPO) at 17 starts. Both models start from the same physical state. TacMimic also receives initial contact. Every four steps in a 744-step cycle, we replay the same 32-step control sequence in both models, crossing the cycle boundary as needed. This yields 186 overlapping windows per trajectory and 9,486 in total.

\lead{Marker error.}
Let $y_t\in\mathbb R^6$ stack the two unbounded shaft points $y_t^\pm=p_t\pm d v_t$. At horizon $h$ we average their distances to MuJoCo under the same control sequence,
\begin{equation}
 e_{t,h}=\tfrac12\sum_{\sigma\in\{+,-\}}
 \|\hat y_{t+h}^{\sigma}-y_{t+h}^{\sigma}\|_2.
 \label{eq:marker}
\end{equation}
The target here is simulated motion. Table~\ref{tab:outcomes} instead scores deviations from the desired path.

\lead{Local action sensitivity.}
When a joint target changes slightly, does the model predict which way the two points move? Let $J_h$ denote the simulator Jacobian of $y_{t+h}$ with respect to $u_t$, with later controls fixed. We differentiate the model and compare the resulting $6\times20$ matrices per probe,
\begin{equation}
 \widehat J_h=\frac{\partial\hat y_{t+h}}{\partial u_t},\quad
 A_h=\frac{\langle\widehat J_h,J_h\rangle_F}
 {\|\widehat J_h\|_F\|J_h\|_F}.
 \label{eq:jacobian}
\end{equation}
The subscript $F$ indicates a Frobenius inner product or norm. We also measure $\|\widehat J_h-J_h\|_F$ in m/rad to capture scale. No probe had a zero norm and we applied no small-norm cutoff.

At 24 phases per trajectory we restore the same integration state for each sign of a 1\,mrad perturbation to each joint. We estimate columns by central differences and average over 1,224 probes. Policy gradients also depend on rewards, the critic and future actions.

\widefig{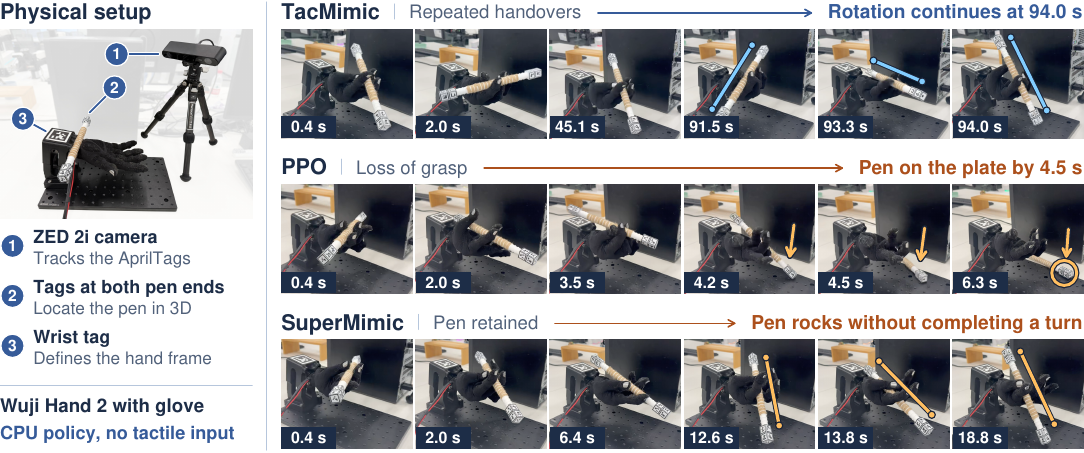}{\textbf{Physical setup and observed outcomes.} Times refer to each recording and intervals vary by row. Lines indicate shaft direction. Arrows mark the falling pen and its resting place. TacMimic is still rotating in the last frame shown. The full trial ended in a stall after 23 turns.}{fig:hardware}

\tabled{\label{tab:dynamics}\textbf{One-step predictions at the final checkpoint.} We compare three world models against MuJoCo on the same trajectories. Marker error is in mm, $A_1$ is the Jacobian cosine, and Jacobian error is in m/rad.}{
\small\setlength{\tabcolsep}{1.5pt}\renewcommand{\arraystretch}{1.28}
\begin{tabular*}{\columnwidth}{@{\extracolsep{\fill}}lrrr@{}}
\toprule
World model & Marker error $\downarrow$ & $A_1$ $\uparrow$ & Jacobian error $\downarrow$\\\midrule
SuperMimic & 20.14 & 0.314 & 0.148\\
No encoder & 2.84 & 0.612 & 0.087\\
\textbf{TacMimic} & \textbf{1.92} & \textbf{0.648} & \textbf{0.081}\\
\bottomrule
\end{tabular*}}

\lead{Position accuracy and local response.}
At 10,000 iterations, SuperMimic and TacMimic have similar one-step marker errors (2.58 and 2.48\,mm), while their Jacobian cosines differ substantially (0.453 and 0.595, Figure~\ref{fig:diagnostics}A1,B). Averaging over sources at each placement, TacMimic improves $A_1$ by 0.118--0.178 at all 17 placements and reduces marker error at 15.

\lead{Disturbance strength.}
From 80\% to full strength (Appendix~\ref{app:strength}), one-step marker error rose from 2.58 to 50.53\,mm for SuperMimic and from 2.48 to 3.31\,mm for TacMimic (Figure~\ref{fig:diagnostics}A1). The hold limit and force scale changed together, so their effects cannot be separated.

\lead{Error across horizons.}
At 12,000 iterations, SuperMimic's mean marker error fell from 50.53\,mm at step 1 to 33.75\,mm at step 2, then rose to 40.93\,mm at step 8 (Figure~\ref{fig:diagnostics}A1--A2). Equation~\ref{eq:marker} measures error at each endpoint. The lower eight-step error reflects partial cancellation of the initial position error and does not imply more accurate long-horizon prediction.

\lead{Final checkpoints.}
Table~\ref{tab:dynamics} compares the models at 20,000 iterations. The unencoded model reaches $A_1=0.612$ and TacMimic reaches 0.648. TacMimic exceeds SuperMimic at all ten checkpoints on average and on each source at the final checkpoint (Figure~\ref{fig:diagnostics}B,C).

\lead{Perturbation sensitivity.}
Halving the perturbation to 0.5\,mrad gives final cosines of 0.316 and 0.650. The cosine between simulator estimates at the two perturbation sizes falls from 0.905 at one step to 0.498 at four. At four steps the two model cosines at 1\,mrad are 0.107 and 0.174. Longer-horizon derivatives are harder to interpret.

\subsection{Sim-to-real transfer}
\label{sec:hardware}

\lead{Sensing and control.}
A ZED~2i tracks AprilTags at both pen ends (Figure~\ref{fig:hardware}). A fixed wrist tag calibrated over several frames maps pen pose into the palm frame. We retain the latest valid pose during brief gaps and apply Kalman filtering. The ONNX actor runs on a CPU at a nominal 50\,Hz with joint feedback, two shaft points, the last action and a reference with preview. Appendix~\ref{app:transfer} details calibration and control.

\lead{Cyclic reference tracking.}
We hold the reference at its first frame to establish a grasp. We then cycle the two-turn reference, omitting its duplicate endpoint. At frame $k$ the preview at offset $j$ uses $(k+j)\bmod 744$. We retain the previous action and smoothed residual when the reference wraps.

\tabled{\label{tab:hardware}\textbf{Physical turns on a gloved right Wuji Hand~2.} We count complete rotations in the intended direction, one trial per~policy.}{
\small\renewcommand{\arraystretch}{1.35}
\begin{tabular*}{\columnwidth}{@{\extracolsep{\fill}}lr@{}}
\toprule
Policy & Completed turns $\uparrow$\\\midrule
PPO & 0\\
SuperMimic & 0\\
\textbf{TacMimic} & \textbf{23}\\
\bottomrule
\end{tabular*}}

\lead{Outcomes.}
PPO dropped the pen before one turn. The clip does not identify the PPO variant. SuperMimic retained the pen but rocked it back and forth. TacMimic completed 23 consecutive turns and then stopped rotating (Table~\ref{tab:hardware}). 

\subsection{Does the model use the measured contact?}
\label{sec:timing}

We hold the TacMimic model, normalization, simulator states and joint targets fixed and change only the initial contact.

\lead{Within-trajectory permutation.}
We replace each initial contact tensor with one from a different time in the same trajectory. The permutation preserves correlations among fingers within each reading.

\inlinefigure{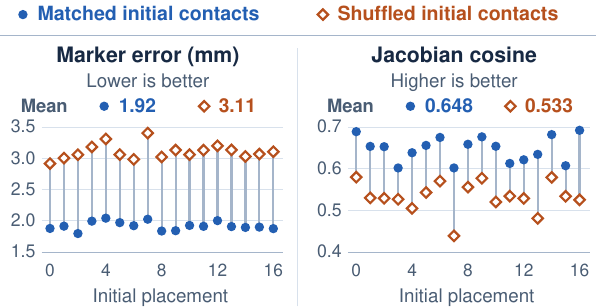}{fig:timing}{
\textbf{Effect of shuffling initial contacts.} Each line pairs two evaluations at one placement, averaged over the three trajectory sources. Placement 0 is the nominal grasp.}

\lead{Paired results.}
All 17 placements show the same direction of change (Figure~\ref{fig:timing}). Shuffling raises marker error from 1.92 to 3.11\,mm and lowers $A_1$ from 0.648 to 0.533. The paired differences span 1.04--1.38\,mm and 0.074--0.167 in cosine. Shuffling can produce physically inconsistent grasps. This test measures sensitivity to alignment without isolating the contribution of contact during training.

\setlength{\intextsep}{4.5pt plus 1.5pt minus 2pt}
\setlength{\parskip}{1.8pt plus .5pt minus 1.2pt}
\captionsetup[table]{skip=4pt}
\section{Discussion}

\subsection{Local derivatives and long-horizon prediction}

The derivative test starts at a simulator state. In open loop, each predicted state becomes the next input. Errors at a release can alter which finger the model expects to bear load during the next exchange. We test the resulting forecast at the fitting horizon of eight steps and the policy horizon~of~32.

\tabled{\label{tab:horizon}\textbf{Open-loop marker error by trajectory source.} Each entry averages the error in Eq.~\ref{eq:marker} (mm) at the indicated step over 3,162 windows per source. The final row averages all 9,486 windows. Bold marks the lower error at step 32.}{
\small\setlength{\tabcolsep}{1.6pt}
\begin{tabular*}{\columnwidth}{@{\extracolsep{\fill}}lrrrrrr@{}}
\toprule
&\multicolumn{3}{c}{SuperMimic model}&\multicolumn{3}{c}{TacMimic model}\\
\cmidrule(lr){2-4}\cmidrule(l){5-7}
Source & 1 & 8 & 32 & 1 & 8 & 32\\\midrule
SuperMimic & 10.12 & 11.63 & \textbf{15.16} & 2.44 & 12.56 & 41.14\\
TacMimic & 24.98 & 32.54 & 73.25 & 1.06 & 4.01 & \textbf{7.25}\\
PPO & 25.32 & 40.60 & 78.23 & 2.26 & 11.99 & \textbf{23.42}\\\midrule
All & 20.14 & 28.26 & 55.55 & 1.92 & 9.52 & \textbf{23.94}\\
\bottomrule
\end{tabular*}}

\lead{A reversal on SuperMimic trajectories.}
TacMimic has lower one-step error on all three sources. On SuperMimic trajectories the gap closes by step eight, when the errors are 11.63\,mm for SuperMimic and 12.56\,mm for TacMimic. At step 32 (0.64\,s), SuperMimic has the lower error (15.16 versus 41.14\,mm). The ordering on TacMimic and PPO trajectories stays the same at all three horizons (Table~\ref{tab:horizon}).

With equal weight on each source, TacMimic reduces mean error at step 32 from 55.55 to 23.94\,mm (56.9\%). The size and even the sign of this difference depend on the mix of trajectories used for evaluation.

\subsection{How closely does the hand follow the reference?}

The actor can alter the grasp to track the pen. We measured absolute joint deviations from the same command phase as Eq.~\ref{eq:metrics} during the single-cycle TacMimic replays in Figure~\ref{fig:loads}. We pooled 17 starts, 744 steps per start and four joints per finger. Across all 252,960 joint samples the mean deviation was $13.21^\circ$ and the 95th percentile was $35.02^\circ$.

\tabled{\label{tab:fingers}\textbf{Hand tracking over one cycle.} Absolute joint-angle error in degrees. Each finger contributes 50,592 observations.}{
\small\setlength{\tabcolsep}{1.6pt}
\begin{tabular*}{\columnwidth}{@{\extracolsep{\fill}}lrrrrr@{}}
\toprule
 & Thumb & Index & Middle & Ring & Little\\\midrule
Mean &14.02&11.91&11.83&14.26&14.01\\
95th percentile &36.57&34.05&33.81&35.33&34.92\\
\bottomrule
\end{tabular*}}

These deviations measure fidelity to a particular hand posture. A policy can place the pen accurately with a different finger configuration. The long-duration test in Table~\ref{tab:outcomes} scores object tracking only.

\subsection{What the comparisons establish}

\lead{Contact pathways.}
The 42-dimensional representation retains normal loads but discards the direction of the local resultant. The two 105-dimensional variants restore that information and a corresponding prediction loss. Table~\ref{tab:outcomes} separates the gain observed with unencoded vectors from the smaller additional improvement with the encoder. Adding vectors changes both the inputs and the prediction targets.

The model reads contact, predicts it, and passes it to later transitions. The critic also observes it. Isolating each contribution requires training with model-only and critic-only contact under matched normalization, alongside the existing models. Stopping gradients through predicted contacts while preserving forward values would test the second term in Eq.~\ref{eq:contactpath}. The permutation in Figure~\ref{fig:timing} tests only the initial measurement.

\lead{Reference dependence.}
We also evaluated a separately trained policy with the reference removed. It finished 3 of 2,048 trials with at least one net turn after 10\,s. That evaluation changed the controller and stopping rules and scored final progress instead of first crossings (Table~\ref{tab:outcomes}). This comparison cannot quantify the isolated benefit of preview.

\lead{Evaluation protocols.}
We used MuJoCo 3.11.0 for closed-loop scoring and derivative probes. We rescored the two archived vector-force runs from saved poses through the first cap crossing, checking unwrapped turns against stored counts. We used MuJoCo 3.17.0 for the illustrative trace (Figure~\ref{fig:handover}), loads (Figure~\ref{fig:loads}) and joint deviations (Table~\ref{tab:fingers}), sampled at 50\,Hz. These separate replays contribute no long-run scores.

\lead{Scope.}
All placements share one pen design and reference. The 17 placements measure sensitivity to initial conditions. Transfer to different objects and motions and repeatability on hardware remain open.

\section{Conclusion}

In this work, we presented TacMimic, a model-based reinforcement learning algorithm that leverages a tactile-aware differentiable world model for dexterous hand-object tracking control. Our findings demonstrate that tactile information, particularly local contact force vectors, enables the world model to more accurately capture contact-rich dynamics and the sensitivity of hand-object motion to control inputs. By jointly predicting motion and regional contact forces, TacMimic incorporates the evolution of contact interactions into policy optimization. Experiments on continuous pen spinning demonstrate that TacMimic achieves more accurate one-step motion predictions and action Jacobian estimates, while reducing the mean object center position error and axis angular error by 52.5\% and 39.9\%, respectively, relative to a leading MBRL baseline. Furthermore, TacMimic successfully transfers to a physical Wuji Hand~2 in a zero-shot manner, completing 23 consecutive rotations in a single trial without tactile feedback. These results highlight the potential of tactile supervision in world model learning to enable precise dexterous manipulation without requiring tactile sensing at deployment.

\par\endgroup
\clearpage
\begingroup\raggedright
\pdfbookmark[1]{References}{paperrefs}
\urlstyle{same}
\normalsize
\interlinepenalty=10000
\bibliographystyle{icml2027}
\bibliography{refs}
\endgroup

\clearpage
\onecolumn
\appendix
\setlength{\parskip}{5pt plus 1pt minus 1pt}
\section{Simulation and evaluation protocol}
\label{app:scene}

\subsection{Hand, pen and contact geometry}

We attach the gloved right Wuji Hand~2 \citep{wujimodel} to a fixed mount and express the motion of the pen in the palm frame. Each of the five fingers has four actuated joints. The simulator uses joint-specific position gains, damping, friction, reflected inertia and torque limits. The pen is a free rigid body with a cylindrical shaft and a block at each end. Its local positive $x$-axis defines the directed axis $v_t$.

\tabled{\label{tab:scene}\textbf{Fixed scene for the closed-loop benchmark.} All policies in Table~\ref{tab:outcomes} use these settings. The mass follows from the density and volumes of the three simulated parts.}{
\small\renewcommand{\arraystretch}{1.18}
\begin{tabular*}{\linewidth}{@{\extracolsep{\fill}}lll@{}}
\toprule
Component & Property & Evaluation setting \\
\midrule
Hand & Control and geometry & 20 position targets, 48 collision geometries \\
     & Contact model & Sliding friction 0.7, torsional friction 0.005\,m \\
\addlinespace[3pt]
Pen & Overall length and mass & 250\,mm, 25.5\,g \\
    & Shaft & 178\,mm long, 14.9\,mm in diameter \\
    & End blocks & $36\times18\times18$\,mm each, centers at $x=\pm107$\,mm \\
\addlinespace[3pt]
MuJoCo \citep{mujoco} & Integration & Version 3.11.0, \texttt{implicitfast}, four 5\,ms steps per command \\
    & Iteration limits & 10 solver iterations, 20 line search iterations \\
\bottomrule
\end{tabular*}}

The collision geometry determines the contacts resolved by the simulator. For tactile supervision, we aggregate these contacts into 21 anatomical regions (Figure~\ref{fig:method}). The palm region includes the finger bases and palm pads. Each finger contributes three segments and one tip. Glove covers inherit the region of the underlying body, and we exclude the mount. These regions differ from the 21 reference links, which comprise the palm and four links per finger. Each region aggregates a normal load and a local resultant force. We omit contact moments.

The two points $p_t\pm0.10\,v_t$ (in meters) are virtual landmarks 200\,mm apart. Their spacing is fixed across pen geometries, so a change in simulated length does not rescale the tracking target.

\subsection{Reference and training resets}

The two-turn sequence contains 745 samples including a copy of its first frame at the end. We use the 744 distinct phases at 50\,Hz. During training, episodes last at most 120\,s and can span several cycles. We partition the reference into 0.5\,s bins. The sampling distribution mixes uniform weights (20\%) with weights proportional to smoothed failure rates (80\%). This increases exposure to difficult phases while maintaining coverage of the sequence. At 15\% of resets, we instead hold the first frame for 0.5--3\,s so the hand learns to establish a grasp.

With probability 0.25 we retain the reference pen pose. Otherwise, we draw up to eight candidates in the local pen frame. Axial displacement, tilt and roll follow triangular distributions with mode zero and respective ranges of $\pm15$\,mm, $0$--$10^\circ$ and $\pm30^\circ$. We sample radial displacement uniformly from 0 to 15\,mm and azimuths uniformly around the shaft. We accept the first pose that maintains hand contact with maximum penetration at most 1\,mm deeper than at the reference pose. If all candidates fail, we use the reference pose.

\subsection{Paired evaluation and turn counting}

Each of the six policies starts at phase zero from the same 17 stored states. We preserve the initial hand pose and velocities, set the previous raw action and residual to zero, and read the pen pose directly from the simulator. The rotations reported in Section~\ref{sec:eval} describe the full initial orientation change, including roll. The axis metric in Eq.~\ref{eq:metrics} ignores roll.

Let $b_1,b_2$ be the first two right singular vectors of the matrix with rows $(v_k^\star)^\top$ for the 744 phases. Define the projected angle $\vartheta_t=\operatorname{atan2}(b_2^\top v_t,b_1^\top v_t)$. With sign $\epsilon\in\{-1,1\}$ chosen to make reference progress positive, the net turn count $N_t$ evolves as
\begin{equation}
 N_0=0,\qquad N_{t+1}=N_t+\frac{\epsilon}{2\pi}\operatorname{wrap}_{[-\pi,\pi]}(\vartheta_{t+1}-\vartheta_t).
 \label{eq:turns}
\end{equation}
We apply the tracking thresholds before crediting each step. A reversal decreases $N_t$. We end a trial at the first valid crossing of 2,000 turns and include that step in its error average. The training timeout does not apply to this test.

\clearpage
\section{Training hyperparameters and reward}
\label{app:training}

\subsection{Optimization and replay}
\label{app:strength}

\tabled{\label{tab:settings}\textbf{Shared training settings.} The four model-based variants (Table~\ref{tab:outcomes}) differ in contact representation and prediction targets. Each iteration collects data and updates the model ten times (Algorithm~\ref{alg:training}).}{
\small\renewcommand{\arraystretch}{1.01}
\begin{tabular*}{\linewidth}{@{\extracolsep{\fill}}lll@{}}
\toprule
Stage & Quantity & Setting\\
\midrule
Collection & Parallel environments, iterations, seed & 2,048 environments, 20,000 iterations, seed 42\\
& Initial collection and replay capacity & 64 and 1,000 steps per environment, respectively\\
& New steps per iteration, exploration & Alternating 2 and 3 steps, Gaussian action noise ($\sigma=0.1$)\\
\addlinespace[2pt]
Model & Fitting before actor and critic updates & 500 iterations\\
& Batch and supervision horizon & 2,048 windows per update, $K=8$ steps\\
\addlinespace[2pt]
Actor & Starts and rollout horizon & 1,024 starts per update, $H=32$ steps\\
& Optimizer & AdamW, $(\beta_1,\beta_2)=(0.9,0.95)$, zero weight decay\\
\addlinespace[2pt]
Critic & Return and regression & $\gamma=0.99$, $\lambda=0.95$, five epochs of four batches each\\
\addlinespace[2pt]
All networks & Initial learning rate and clipping & $2\times10^{-4}$, gradient norm limit 1\\
\bottomrule
\end{tabular*}}

\lead{Disturbance strength.}
Following Wuji-MJLab \citep{wuji}, we scale force by object weight to keep acceleration comparable across masses. At full strength, each pulse starts with a force of 1--2 times the object's weight and an angular acceleration of up to $375\,\mathrm{rad/s^2}$. Both decay over 0.2--0.4\,s. The intensity $c\in[0,1]$ scales object forces and torques and fingertip forces. With probability $0.06c$ per eligible step, three joint targets are held for a duration sampled uniformly from one to $\operatorname{round}(1+4c)$ steps.

We exclude 204 environments from model fitting. When possible, we sample 25\% of each batch within 16 steps before a failure, excluding timeouts, and the rest uniformly. Only the failure classifier uses importance weights. The actor samples valid states uniformly across all environments. We use Adam for the model, failure classifier and critic. At iteration $i=0,\ldots,19{,}999$ we multiply the initial learning rate by $0.03+0.97(1+\cos(\pi i/250{,}000))/2$. We clip each actor gradient component to $[-0.1,0.1]$.

\subsection{Tracking reward during policy optimization}

All errors compare the predicted post-command state to the current reference frame. Write $\rho_\sigma(e)=\exp[-(e/\sigma)^2]$ with distances in meters. Let $e_p$ be the center error and $e_m$ the mean Euclidean error of the two unbounded shaft points relative to their reference locations. Let $e_{\ell,i}$ be the position error of link $i$ and $e_{q,j}$ the absolute angular error of joint $j$ divided by its range. The tracking component is
\begin{equation}
 R_t=2\rho_{0.05}(e_p)+8\rho_{0.04}(e_m)
 +\frac{1}{21}\sum_{i=1}^{21}\rho_{0.025}(e_{\ell,i})
 +\frac{1}{20}\sum_{j=1}^{20}\rho_{0.1}(e_{q,j}).
 \label{eq:trackreward}
\end{equation}
We average the two point errors before applying the kernel. For links and joints we apply the kernel separately to each error. The action cost uses the raw differences $\Delta a_t=a_t-a_{t-1}$ and $\Delta^2a_t=\Delta a_t-\Delta a_{t-1}$. Let $\tau_{tj}$ be the clipped proportional--derivative torque estimate, with nominal limit $\tau_j^0$ and environment-specific limit $\tau_j^{\max}$. For step duration $\Delta t=0.02$ in seconds, the motor load variable $h_{tj}$ and the reward in Eq.~\ref{eq:return} are
\begin{align}
 h_{t+1,j} &= \operatorname{clip}\!\left(h_{tj}+\Delta t\left[\min\!\left(1,\frac{|\tau_{tj}|}{\tau_j^{\max}}\right)-\frac{h_{tj}}{2}\right],0,1\right),\label{eq:motor}\\
 r_t &= \Delta t\left[R_t-0.1\left(\|\Delta a_t\|_2^2+\|\Delta^2a_t\|_2^2\right)
 -\sum_{j=1}^{20}\left(\left(\frac{\tau_{tj}}{\tau_j^0}\right)^2+
 4\frac{[h_{t+1,j}-0.8]_+}{0.2}\right)-\sum_{k=1}^{15}P_{tk}\right].\label{eq:rewardfull}
\end{align}
Here $[x]_+=\max(x,0)$ and $P_{tk}$ denotes a predicted finger collision probability. These 15 outputs are separate from the 21 regions used for pen contact supervision. The reward has no turn bonus.

\lead{PPO comparisons.}
Both simulated PPO baselines \citep{wuji} collect 40 steps per environment and use four epochs of 32 minibatches, a learning rate of $10^{-4}$ and a clipping ratio of 0.2. The smoothness variant increases the action difference coefficient to 0.3. The relaxed variant reduces both hand tracking weights from 1 to 0.2.

\clearpage
\section{Sim-to-real transfer}
\label{app:transfer}

\subsection{Variation in simulated dynamics and sensing}

We sample physical parameters once when we create each training environment (Table~\ref{tab:transfer}). We vary pen length and diameter independently and recompute inertia at the sampled mass. Calibration errors persist within an episode, while pose jitter varies across frames. For the benchmark in Appendix~\ref{app:scene}, we fix the geometry and read the state directly.

\tabled{\label{tab:transfer}\textbf{Randomization during training.} Multipliers apply to nominal simulator parameters. Translation ranges are per coordinate. Rotation magnitudes refer to perturbations about a sampled axis.}{
\small\renewcommand{\arraystretch}{1.16}
\begin{tabular*}{\linewidth}{@{\extracolsep{\fill}}lll@{}}
\toprule
Time scale & Parameter & Range or rule\\
\midrule
Environment & Pen length and shaft diameter & 205--265\,mm and 14--16\,mm\\
            & Pen mass & $0.4$--$1.6$ times 30\,g (12--48\,g)\\
            & Glove sliding friction & $0.35$--$1.4$ (absolute coefficient)\\
            & Glove torsional friction & $0.5$--$2.0$ times nominal\\
            & Proportional and derivative gains & $0.9$--$1.1$ and $0.8$--$1.1$ times nominal, respectively\\
            & Joint encoder bias & $\pm0.01$\,rad\\
\addlinespace[3pt]
Episode     & Camera position and orientation bias & $\pm8$\,mm and $\pm0.05$\,rad\\
\addlinespace[3pt]
Control step & Joint position noise & $\pm0.015$\,rad\\
            & Camera position and orientation jitter & $\pm2$\,mm and $\pm0.015$\,rad\\
            & Visual delay and missing samples & One step of delay, gaps of up to 40 steps\\
\bottomrule
\end{tabular*}}

At each step, a visual gap starts with probability 0.03 or continues with probability 0.78. We retain the last visual estimate while updating joint feedback. During training we subtract the simulated encoder bias from the targets in Eq.~\ref{eq:actor} and occasionally hold three joint targets fixed for up to five steps.

\subsection{Physical apparatus and pose estimation}

We mount a gloved right Wuji Hand~2 with the palm facing upward (Figure~\ref{fig:hardware}). A stationary ZED~2i observes a wrist AprilTag and AprilTags at both ends of the pen. Let \({}^{A}T_B\) map coordinates from frame $B$ to frame $A$. We denote the camera, wrist tag, palm and pen frames by $C,W,P,O$, respectively.

We estimate \({}^{C}T_W\) over multiple valid frames, using the componentwise median translation and the normalized mean of sign-aligned quaternions. We then hold this transform fixed. For the pen, we fit a single rigid pose to the visible marker corners using the camera intrinsics and the known geometry of the two ends. Combining this estimate with the fixed wrist-to-palm calibration gives
\begin{equation}
 {}^{P}T_O = {}^{P}T_W\,({}^{C}T_W)^{-1}\,{}^{C}T_O .
 \label{eq:transform}
\end{equation}
The translation gives the pen center and the first rotation column gives its directed axis. We apply Kalman filtering to the visual observations and retain the latest valid estimate during brief tracking gaps. The actor receives the two bounded shaft points constructed from this pose. It has no access to camera images, marker identities or contact measurements.

\subsection{Policy execution with a cyclic reference}

We run the ONNX actor on the CPU at a nominal 50\,Hz. The current input contains 89 reference values and 66 feedback values. Feedback comprises 20 joint angles, 20 scaled velocities, six point coordinates and the previous 20-dimensional raw action. We estimate velocities by low-pass filtering finite differences of the measured angles. Each of ten preview frames appends a validity bit to its 89 reference values. All previews are valid under cyclic playback, giving $155+10\times90=1{,}055$ inputs. The actor outputs 20 residuals.

With the first frame held fixed, the actor adjusts the grasp using live observations. Once playback begins, we compute the phase from elapsed time rounded to the nearest 20\,ms interval, modulo 744. Neither this transition nor a cycle boundary clears the previous action, the residual filter or the joint velocity filter. We enforce joint limits after adding the residual to the reference. The servo interpolates to each new target over the control interval at a nominal 1\,kHz. Table~\ref{tab:hardware} counts observed physical rotations independently of how many times the reference repeats.

\end{document}